# FROM STRUCTURAL DISTANCES TO METRIC LEARNING

*A Conceptual Review of Architectural Floor Plan Retrieval Methods*

DMITRII GALIMZIANOV[1], GUY AUSTERN[2]
[1,2]*Technion*
[1]*dmitrii.g@campus.technion.ac.il,* [2]*guyaustern@technion.ac.il*

**Abstract.** Floor plan similarity supports an important architectural task: finding relevant precedents that can inform emerging, AI-assisted workflows for design, comparison, and adaptation. Yet architectural similarity is difficult to define computationally, because plans may resemble one another in shape, spatial organization, function, or other design qualities. This paper reviews recent approaches to floor plan retrieval and examines how these different notions of similarity are represented, learned, and evaluated. Based on 15 studies published since 2021, we distinguish four methodological groups: structural distances, engineered similarity, reconstruction-based learning, and metric learning. We further examine how retrieval quality is assessed across these approaches. The review shows that while recent methods learn similarity functions from data, they are commonly supervised by predefined geometric measures rather than architectural judgement. We therefore argue that future retrieval systems should be grounded more directly in human assessments of architectural similarity and evaluated through shared, ranking-based benchmarks.

**Keywords.** Floor plan retrieval, Floor plan recommendation, Floor plan similarity, Machine learning, Representation learning, Metric learning, Retrieval quality, Ranking metrics.

## 1. Introduction

Designing floor plans requires balancing numerous architectural qualities, including spatial organization, ergonomics, environmental performance, regulations, and user expectations. While some of these can be explicitly formalized and optimized computationally (Nagy et al., 2017), changing requirements and contexts call for design processes that extend **beyond optimization** toward **adaptation and responsiveness**. Architectural precedents provide one means of supporting this process by allowing previous, human-designed solutions to be retrieved, interpreted, and adapted to new conditions.

Floor plan similarity provides a computational basis for such precedent-based reasoning. For non-professional users, it enables similarity-based search and recommendation on online real-estate platforms (Sharma and Chattopadhyay, 2018). In architectural practice, precedent retrieval can support early-design inspiration (Park et al., 2023), while relevant cases can be further reused or adapted through case-based reasoning (Eisenstadt et al., 2024). More recently, similarity-based retrieval has been integrated into generative design workflows (Wang et al., 2025), while similarity measures have also been used to evaluate generated floor plans against existing designs (Engelenburg et al., 2023).

A central question is therefore **how floor plan similarity should be defined computationally**. Floor plan retrieval task provides us with an excellent sandbox for comparing various notions of similarity through ranking metrics or human evaluation.

Existing surveys present a useful summary of related research but offer limited conceptual organization of the mechanisms used to compute similarity. Khade et al. (2025) summarize floor plan retrieval methods in terms of their models, datasets, and performance, while Ling et al. (2025) organize the literature around the features used to represent floor plans — semantic, spatial, shape, and texture — and the algorithms used to extract and combine them. However, a comparative account of the **underlying paradigms through which similarity is defined or learned** remains lacking.

An especially important case is **metric learning**, where similarity relationships directly supervise the organization of a learned embedding space. Metric learning has demonstrated strong performance in other retrieval domains; in large-scale image retrieval, for example, such methods have outperformed earlier deep feature-embedding approaches on standard benchmarks (Song et al., 2015). However, its role, advantages, and limitations relative to other floor plan similarity paradigms remain poorly articulated.

A second gap concerns **evaluation methodology**. Existing surveys report retrieval performance metric values, but do not treat the choice of a specific metric itself as a distinct subject of comparative analysis. Together, these limitations make it difficult, particularly for architectural readers, to relate individual technical methods to broader similarity paradigms, compare their trade-offs, and assess whether newer approaches actually produce better retrieval.

This review therefore provides a **comparative conceptual synthesis of methods for computing and evaluating floor plan similarity**. It addresses two research questions: **RQ1**. What principal methodological paradigms are used to compute floor plan similarity, how do they differ in their assumptions, advantages, and limitations, and what does metric learning offer over preceding paradigms? **RQ2**. How is the retrieval quality of these methods evaluated, and what limitations characterize current evaluation practices

To answer these questions, we adopt the **conceptual-review** approach of Hulland (2020), emphasizing synthesis and conceptual organization rather than exhaustive coverage. We searched Scopus using all combinations of *floor plan* and *floorplan* with *similarity*, *retrieval*, and *recommendation*, focusing on studies published since 2021, when metric learning was first applied to floor plan similarity (Patil et al., 2021). In Chapter 2, individual methods are synthesized into broader paradigms according to how floor plan similarity is defined or learned, while Chapter 3 compares the approaches used to evaluate retrieval quality.

## 2. Computational Paradigms of Floor Plan Similarity

Among the 15 retrieved papers, we identified four groups: **structural similarity** (4 papers), **engineered similarity** (3 papers), **reconstruction-based learning** (4 papers), and **metric learning** (6 papers), with some papers spanning multiple categories (see the review data in *https://osf.io/k9h6u/overview?view_only=ec7ed0c130a34efeb5926987b91403ea*).

### 2.1. STRUCTURAL SIMILARITY

A floor plan can be decomposed into semantic information (room functions), geometric information (shapes and dimensions), and topological information (spatial connectivity) (Leng et al., 2023). Semantics and geometry can be represented through images, whereas topology can be encoded as a bubble diagram (or access graph).

Similarity can then be measured directly between these structural representations. Graph Edit Distance (GED) measures the transformations required to convert one access graph into another, whereas Intersection-over-Union (IoU) measures the overlap between corresponding room polygons (Figure 1). For floor plan retrieval, GED variants have been applied independently (Son and Hyun, 2021) and in combination with IoU (Engelenburg et al., 2023). Other retrieval approaches compare parse trees — hierarchical representations of a floor plan's spatial structure (Lee and Stenger, 2021).

The explicitness of structural similarity is accompanied by computational and conceptual limitations. Graph- and parse-tree-based comparisons can be expensive at scale; to address this, Park et al. (2023) trained SimGNN as a surrogate model that approximates GED between floor plan pairs. IoU is computationally simpler but more sensitive to translation, rotation, and scale (Engelenburg et al., 2023).

More fundamentally, structural measures require deciding which architectural components constitute similarity and how they should be weighted. A global contour and internal room geometry, for example, may suggest different similarity relationships. Likewise, floor plans that are identical in room semantics, topology, and geometry may differ substantially in door and window placement, affecting circulation, ergonomics, and visibility while remaining indistinguishable to measures such as IoU or GED. This motivates representations capable of integrating multiple architectural properties more flexibly.

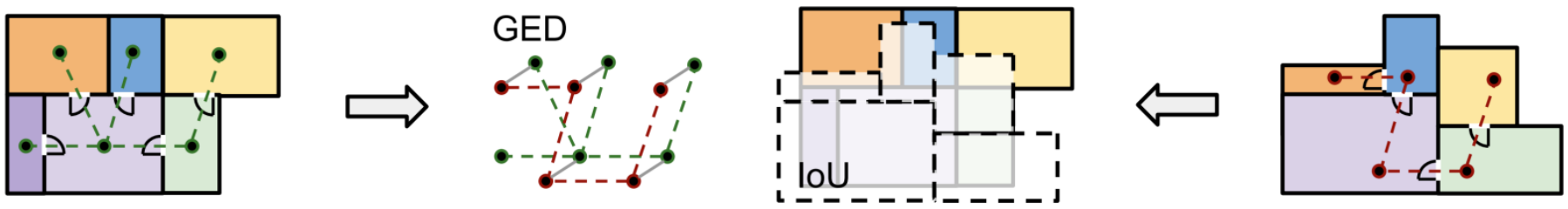

*Figure 1. Structural similarity: GED vs IoU.*

### 2.2. ENGINEERED SIMILARITY

Engineered similarity represents floor plans through explicitly designed features and compares them using predefined matching rules or vector distances, such as cosine or Euclidean (Figure 2). Son and Hyun (2021), for example, converted each floor plan bounding box into a $32 \times 32$ binary grid representing occupied and unoccupied cells, flattened the grid into a vector, and compared plans using cosine similarity. Khade et al. (2023a, 2021) instead represented floor plans through multiple feature descriptors, such as outer shape, corner configurations, and internal objects — some detected using neural networks — and compared them sequentially using predefined matching costs and reranking rules.

This substantially improves scalability and enables efficient nearest-neighbour search, but retrieval quality still depends on the information encoded in the chosen features. For example, binary grids capture global shape while omitting spatial semantics, topology, and functional relationships. Increasing the expressiveness of a manually designed embedding is possible, but progressing toward more complex feature engineering raises a natural alternative: learning the representation directly from the data.

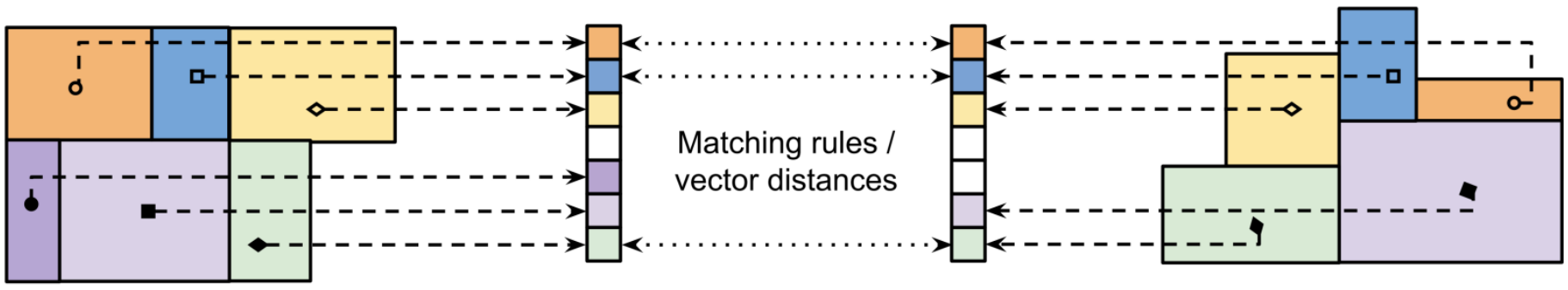

*Figure 2. Engineered similarity.*

## 2.3. RECONSTRUCTION-BASED LEARNING

Unlike algorithmic methods, where representation and comparison rules are specified in advance, learning-based methods infer representations from data through optimization. A common example is an autoencoder that performs a reconstruction task: an encoder maps the input to a lower-dimensional latent representation, and a decoder reconstructs the original higher-dimensional input (Figure 3). Minimizing reconstruction error encourages the latent embedding to retain information needed to describe the floor plan.

In floor plans, autoencoders have been used to learn representations from contour graphs (Jin et al., 2022) and directly from floor plan images (Deshpande et al., 2023; Khade et al., 2023b, 2023c). Compared with hand-crafted embeddings, these approaches can learn richer features without requiring every relevant property to be specified in advance.

However, reconstruction and retrieval are different objectives. An encoder trained to reconstruct a floor plan is encouraged to preserve informative features, but there is no guarantee that architecturally similar plans will become neighbours in the resulting latent space. Retrieval therefore motivates a further step: learning not only the representation, but also the geometry of the embedding space according to a desired notion of similarity.

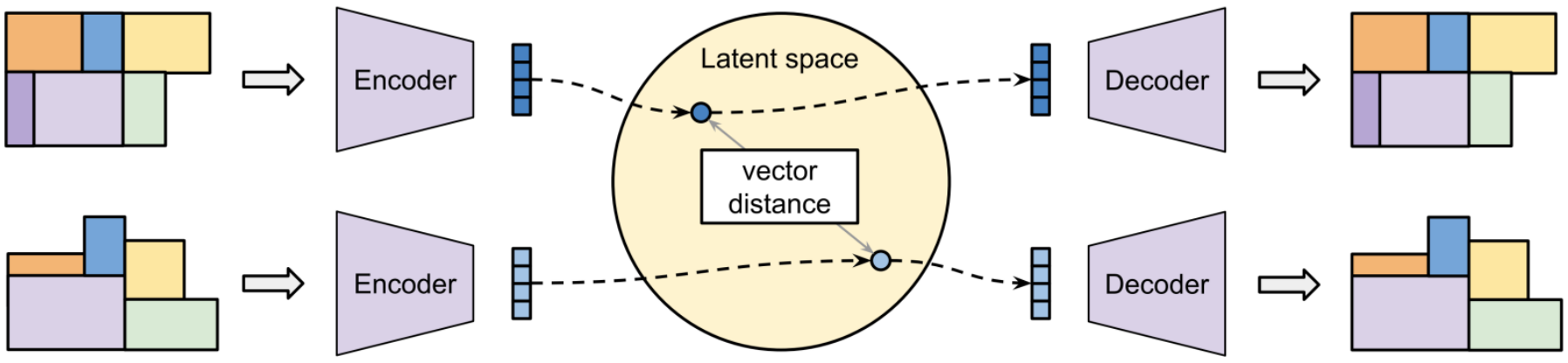

*Figure 3. Reconstruction-based learning.*

## 2.4. METRIC LEARNING

Metric learning addresses this problem by explicitly constructing an embedding space in which similar floor plans are positioned closer together and dissimilar plans farther apart: the training objective directly supervises relative distances between samples.

Two common formulations are contrastive and triplet learning. Contrastive loss operates on pairs, pulling similar samples together while separating dissimilar ones by a predefined margin. Triplet loss instead uses an anchor, a positive sample, and a negative sample, encouraging the positive to be closer to the anchor than the negative (Figure 4). These formulations allow the definition of similarity used during training to determine the organization of the resulting latent space.

Several floor plan retrieval systems follow this paradigm. Kalsekar et al. (2022) trained two Siamese networks with contrastive loss: one defined similarity by outer shape and the other – by number of rooms. During retrieval, the networks were applied sequentially to identify plans satisfying both criteria.

Another line of work uses IoU to construct weak similarity labels. Patil et al. (2021) trained LayoutGMN, a neural graph matching model, using floor plan triplets in which plans with IoU of at least 0.6 were treated as similar. Because LayoutGMN operates on graph representations, the ranking learned by the model does not necessarily coincide with the original IoU ordering. To reduce the computational complexity of LayoutGMN, Shih and Peng (2022) projected floor plans into a three-dimensional space whose Euclidean distances approximate the similarity scores produced by LayoutGMN.

The IoU-supervised training methodology was subsequently adopted in (Jin et al., 2022) and (Zhang et al., 2025). In contrast, van Engelenburg et al. (2025) trained a graph kernel network using triplet loss with GED-based supervision.

These approaches demonstrate the principal advantage of metric learning for retrieval: the similarity function can be learned rather than fully specified manually. At the same time, they expose a central limitation of current research: although the embedding is learned, its supervision is still usually derived from hand-crafted structural measures such as IoU or GED. This raises a question whether learned retrieval systems actually provide a better notion of architectural similarity over previous approaches.

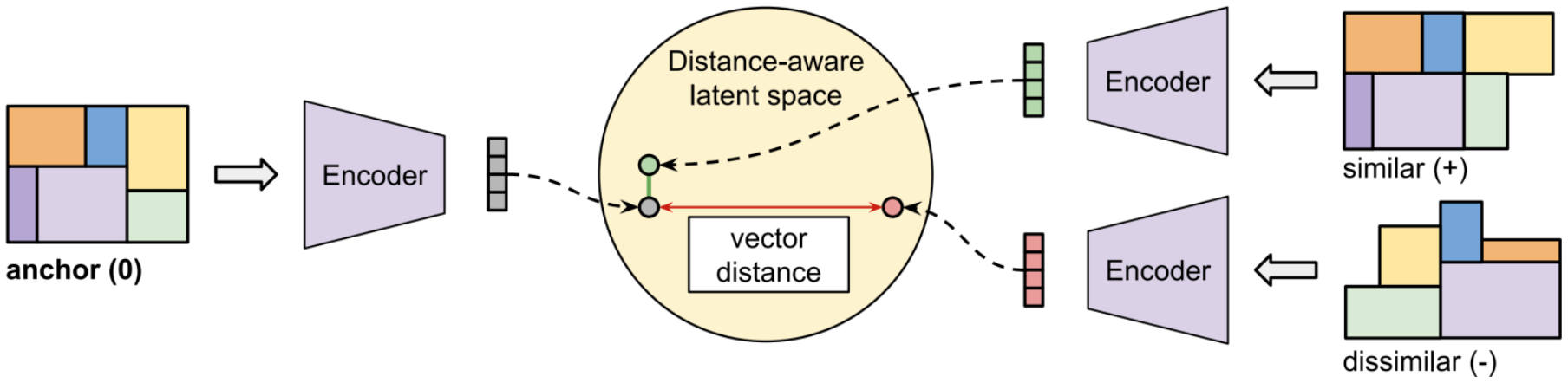

*Figure 4. Metric learning: triplet loss.*

## 2.5. COMPARATIVE SYNTHESIS

The four similarity paradigms can be understood mainly through a trade-off between **controllability** and **learnability**. Greater controllability makes similarity criteria explicit and interpretable, but limits retrieval to properties specified in advance. In contrast, greater learnability reduces manual specification and can capture more complex relationships, but makes the resulting notion of similarity dependent on training data and supervision. A second consideration is **scalability**, particularly whether computation must be repeated during comparison or can be shifted to training and precomputation.

**Structural approaches** maximize controllability because both the representation and similarity measures are explicitly specified, but may require expensive pairwise comparison. **Engineered similarity** retains substantial control while improving scalability through compact, precomputed feature representations. **Reconstruction-based learning** reduces dependence on manually designed features by learning embeddings directly from floor plans; however, reconstruction does not ensure architectural similarity.

**Metric learning** offers the greatest learnability: the resulting notion of similarity depends on the supervision used during training. However, when supervision is derived from IoU or GED, metric learning may merely reproduce them, weakening its justification unless it delivers clear computational advantages. While metric learning improves scalability by precomputing embeddings, this advantage disappears when pairwise interactions are required during inference (van Engelenburg et al., 2025).

## 2.6. METHODOLOGICAL CHALLENGES

**Metric learning should be supervised by human judgement.** In principle, metric learning can align retrieval directly with architects' perception of similarity. In practice, expert-labelled floor plan pairs or triplets are expensive to collect at scale, so existing approaches commonly use structural measures such as IoU or GED as supervision. Few-shot or semi-supervised approaches could provide a practical compromise by combining sparse, high-quality human annotations with larger automatically labelled datasets.

**The best approximation of human judgement should be found.** The analysis conducted in (van Engelenburg et al., 2025) revealed a strong correlation of human perception of similarity with GED while no correlation with IoU. Despite some methodological limitations, this study presents the first attempt to find the best existing approximation of architects' subjective perception of floor plan similarity. Once established, a validated proxy could generate preliminary pairs, triplets, or rankings that experts subsequently correct, substantially reducing annotation effort.

**Human judgements should be collected systematically.** Expert supervision is useful only if the annotation procedure itself is reliable. Existing studies do not provide a standardized protocol, and their methodological choices differ substantially. Patil et al. (2021), for example, collected crowdsourced annotations through Amazon Mechanical Turk and considered a result relevant when at least 6 of 10 participants agreed. Jin et at. (2022), in contrast, recruited professionals and graduates in real estate and indoor-scene analysis and used a 7-of-10 agreement threshold. Moreover, the resulting annotations are not publicly released. Without shared protocols and data, it is difficult to assess consistency or reproduce findings across studies.

## Evaluating Retrieval Quality

The increasing sophistication of similarity functions does not itself guarantee better retrieval. Their value must therefore be established empirically. Existing evaluation approaches range from qualitative inspection of retrieved examples to quantitative metrics that assess either relevance or ranking quality.

### 3.1. QUALITATIVE / VISUAL EVALUATION

The most direct evaluation of a retrieval system is to present a query together with its top-k retrieved floor plans. Results from several methods can also be compared visually; Patil et al. (2021), for example, compared the top-five plans retrieved by IoU, a baseline model, and LayoutGMN.

Such examples are useful for illustrating retrieval behaviour and identifying qualitative differences between methods. However, they describe only selected queries and may therefore be unrepresentative or inadvertently cherry-picked. Visual evaluation alone cannot establish retrieval performance across an entire dataset.

### 3.2. QUANTITATIVE EVALUATION: ORDER-INSENSITIVE METRICS

A common quantitative approach reduces retrieval to binary relevance: each retrieved floor plan is classified as relevant or irrelevant to the query. Precision measures the proportion of retrieved samples that are relevant, whereas Recall measures the proportion of all relevant samples that are retrieved.

Several studies define relevance through predefined architectural categories, for example requiring the query and retrieved plan to share the same room-count category and global layout-shape category (Kalsekar et al., 2022; Khade et al., 2021, 2023a, 2023b, 2023c). Precision@K and Recall@K restrict this evaluation to the first K retrieved results, with relevance alternatively determined by human judgements or IoU thresholds (Jin et al., 2022; Patil et al., 2021).

These metrics are useful for evaluating which plans are retrieved but ignore their ordering within the result list. A relevant floor plan appearing first and the same plan appearing near the end can contribute equally to the score, although the two outcomes are clearly different from the user's perspective.

### 3.3. QUANTITATIVE EVALUATION: ORDER-SENSITIVE METRICS

Ranking metrics address this limitation by rewarding systems that place relevant results earlier. Average Precision@K (AP@K) incorporates the positions of relevant samples, while Normalized Discounted Cumulative Gain@K (NDCG@K) additionally supports graded relevance, distinguishing, for example, highly relevant, moderately relevant, and irrelevant results (Järvelin and Kekäläinen, 2002).

Such metrics are standard in information retrieval but, to our knowledge, have not been adopted in floor plan retrieval research. Instead, Patil et al. (2021) introduced an unsupervised Overlap@K, later also used by Jin et al. (2022). Although order-sensitive, the metric evaluates retrieval stability rather than retrieval quality and should therefore be complemented by a relevance-based ranking metric such as AP@K.

### 3.4. QUANTITATIVE EVALUATION: PARTIAL RANKING METRICS

Metric-learning studies also commonly report triplet classification accuracy: the proportion of triplets in which the anchor is closer to the positive sample than to the negative sample, optionally by a predefined margin. Floor plan retrieval studies have used this measure with triplets constructed from human judgements or IoU-based relevance (Jin et al., 2022; Patil et al., 2021; Zhang et al., 2025).

Triplet accuracy evaluates only a local ordering between two alternatives relative to one anchor. It therefore verifies whether the learned model reproduces individual similarity relations, but not whether it produces a coherent ranking over a larger candidate set. For a retrieval system, it is consequently more informative as a supplementary metric than as a substitute for full ranking evaluation.

### 3.5. METHODOLOGICAL CHALLENGES

**Retrieval evaluation should reflect ranking quality.** Despite retrieval being fundamentally a ranking problem, existing studies predominantly employ classification-oriented evaluation metrics. However, order-sensitive metrics, such as AP@K better reflect user interaction with retrieval systems. An even more advanced option is the introduction of the degree of relevance, when a retrieved floor plan can be highly relevant, moderately relevant, and irrelevant, that will allow for the application of NDCG@K.

**The ranking novelty of new models should be confirmed quantitatively.** A newly developed similarity function may appear technically different while producing essentially the same ordering as an existing method. Ranking correlation therefore provides a useful first test of whether a method introduces genuinely different retrieval behaviour. Following the comparison proposed in (Engelenburg et al., 2023), Zeng et al. (2025) evaluated one million pairs of RPLAN layouts and found that SSIM and PSNR produced nearly identical similarity scores. Therefore, large-scale comparisons of this kind can complement small user studies. When rankings are nearly equivalent, models can instead be compared on computational complexity, scalability, or robustness.

**Retrieval benchmarking should become standardized.** The lack of common datasets, relevance definitions, and evaluation metrics makes direct comparison between retrieval methods difficult. An open-source benchmark analogous to established text-retrieval frameworks could allow researchers to integrate new similarity functions and datasets while evaluating them under the same ranking protocol. Comparing structural measures, hand-crafted embeddings, and learned similarity on identical data and with identical ranking measures would make performance claims more reproducible and, importantly, help distinguish genuinely new notions of architectural similarity from computational reformulations of existing ones.

## 4. Conclusion

This paper presented a conceptual review of architectural floor plan retrieval, synthesizing recent literature into a unified framework of four retrieval paradigms and four evaluation paradigms. We showed that the field is evolving from manually defined structural similarity toward learned similarity functions, while current metric learning approaches remain constrained by handcrafted supervision and classification-oriented evaluation. We argue that future progress depends on learning architectural similarity from human judgement and developing standardized ranking-based benchmarks. As retrieval becomes an enabling component of adaptive AI-assisted design, principled computational models of architectural similarity will be essential for retrieving, reusing, and adapting architectural knowledge.

## Declaration of AI Use in Writing

ChatGPT was used to enhance the fluency and narrative flow of the manuscript.